\documentclass[journal]{IEEEtran}
\usepackage{graphicx}

\usepackage{amsmath,amssymb}
\usepackage{tikz}
\usepackage{booktabs}
\usepackage{cite}
\usepackage{tabularx}
\usepackage{soul}
\usepackage{subcaption}
\usepackage{balance}

\usepackage[table]{xcolor}
\usepackage{enumitem}

\title{Compress the Observation, Not the Representation: Context-Level Information Bottleneck for JEPA\thanks{This work was partially supported by Natural Sciences \& Eng. Research Council (NSERC) of Canada; NSERC Discovery Grant RGPIN-2023-05654.}}

\author{
S. Kawa Atapour$^{\dag}$, Maryam Hosseini$^{\dag}$, and Arash Mohammadi$^{\dag}$ \vspace{-.4in}
\thanks{${^\dag}$ The authors are with the Department of Cybersecurity and Intelligent Systems Engineering (CISE), Concordia University, Montreal, QC, Canada.}
}

\begin{document}

\maketitle
\begin{abstract}
Joint-Embedding Predictive Architectures (JEPAs) learn representations by predicting one view from another in representation space, without reconstructing the input. Although their predictive objectives encourage representations to preserve information shared across views, they fail to explicitly suppress view-specific information, allowing nuisance factors to remain encoded in the learned embeddings. Applying the Information Bottleneck (IB) principle directly to the context representation is an intuitively appealing approach. However, its direct application can weaken the predictive signal by indirectly affecting the target representation through the exponential moving average (EMA) update. To address this limitation, we propose Context-IB JEPA (CIB-JEPA), a framework that applies the bottleneck to the context observation prior to the representation learning stage. We formulate a context-level IB objective and provide an information-theoretic interpretation of how context compression, combined with cross-view prediction, can encourage preservation of shared predictive information while suppressing view-specific information. Experimental results on STL-10 and Tiny-ImageNet demonstrate that CIB-JEPA improves representation quality, retains its accuracy advantage under view-specific perturbations, and learns sparse, predictive context observations.
\end{abstract}


\vspace{-.15in}
\section{Introduction}
\vspace{-.05in}
Learning predictive representations requires capturing information shared across views while reducing sensitivity to view-specific variations irrelevant to the prediction task. Joint-Embedding Predictive Architectures (JEPAs)~\cite{JEPA,VJEPA,kim2026wifi,JEPA_applications_2,JEPA_applications_3} pursue this by predicting one view's representation from another directly in representation space, without reconstructing the input, avoiding low-level detail reproduction and instead capturing cross-view predictive structure. This aligns with multi-view representation learning~\cite{multi-view-assumption}: under the multi-view assumption, task-relevant information is largely shared across views while view-specific information may be nuisance variability, so preserving cross-view information is the central goal. Prediction in representation space, as in JEPA, encourages exactly this by capturing information useful for predicting one view from the other~\cite{InfoMax, InfoNCE, VJEPA, InfoCL}, thereby preserving cross-view information~\cite{JEPA}. JEPA's predictive objective, however, does not explicitly constrain the amount of view-specific information retained in the learned representations~\cite{Littwin2024}, motivating the incorporation of an Information Bottleneck (IB) to regulate information retention~\cite{ShwartzZivLeCun2024}.

Preserving cross-view information alone, however, may not be sufficient for learning effective representations. Since JEPA's predictive objective primarily encourages information shared across views, it does not explicitly penalize the retention of irrelevant view-specific information. Consequently, representations may simultaneously encode both predictive cross-view information and nuisance factors associated with individual views. While such factors can be useful for reconstruction or generative modeling, they are generally less relevant for learning abstract and transferable representations~\cite{MVIB,VanAssel2025}.
This intuitive observation raises the following question: \emph{can we design a more principled objective for JEPA that explicitly balances the preservation of cross-view information and the suppression of irrelevant view-specific information while remaining faithful to its representation-space predictive paradigm?}

The IB principle~\cite{IB} offers a natural framework for addressing this question: it seeks representations that preserve information relevant to a supervisory signal while discarding unnecessary information about the input. A naive approach is to treat the target representation as this supervisory signal and directly compress the context representation~\cite{VIB-JEPA}. Unlike settings with fixed prediction targets, JEPA's supervisory representation evolves with the context encoder during training, so compressing the context representation also progressively weakens the target representation that provides supervision, leading to degraded downstream performance. This suggests that incorporating IB into JEPA requires avoiding direct compression of the context representation.

\noindent
\textbf{\textit{Contributions:}} To address this limitation, we revisit IB learning from the perspective of the context observation rather than the context representation, introducing a trainable context selector that generates a compressed context observation from which the representation is learned. Building on this formulation, we propose Context-IB JEPA (CIB-JEPA), a framework that incorporates the information bottleneck principle through context-level compression. The contributions of this work are summarized as follows: (1) we identify a limitation of directly applying representation-level IB to JEPA and demonstrate how compression can weaken the predictive representations and their associated supervisory signal, reducing the information in the EMA target and degrading transfer; (2) we formulate a context-level IB objective for JEPA, establishing an alternative to direct representation compression that constrains the context observation while preserving the cross-view predictive learning objective; and (3) we develop a trainable patch-selection compressor to implement the proposed objective and demonstrate through experiments that CIB-JEPA improves linear-probing performance, enhances robustness to view-specific perturbations, and learns sparse context observations.


\vspace{-.1in}
\section{Methodology}
\vspace{-.05in}
\setlength{\textfloatsep}{0pt}
\begin{figure}[t]
    \centering
    \begin{subfigure}[t]{0.48\columnwidth}
        \centering
        \raisebox{-0.1cm}{%
        \hspace{0.0cm}\includegraphics[width=\linewidth]{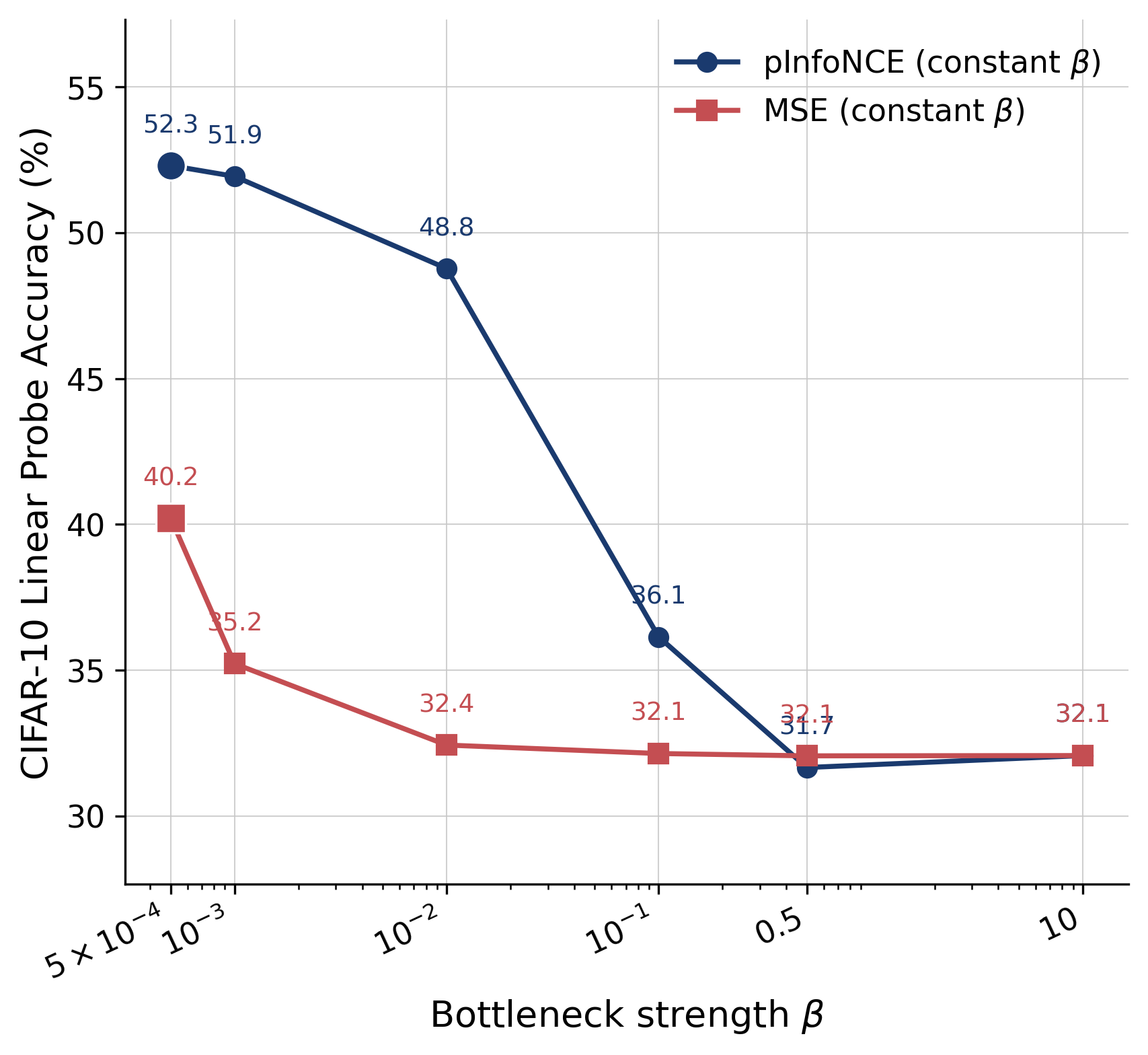}}
        \caption{\footnotesize{Performance degradation under stronger compression.}}
        \label{fig:mot1}
    \end{subfigure}
    \hfill
    \begin{subfigure}[t]{0.48\columnwidth}
        \centering
        \raisebox{0.1cm}{%
        \hspace{-0.1cm}
        \includegraphics[width=\linewidth]{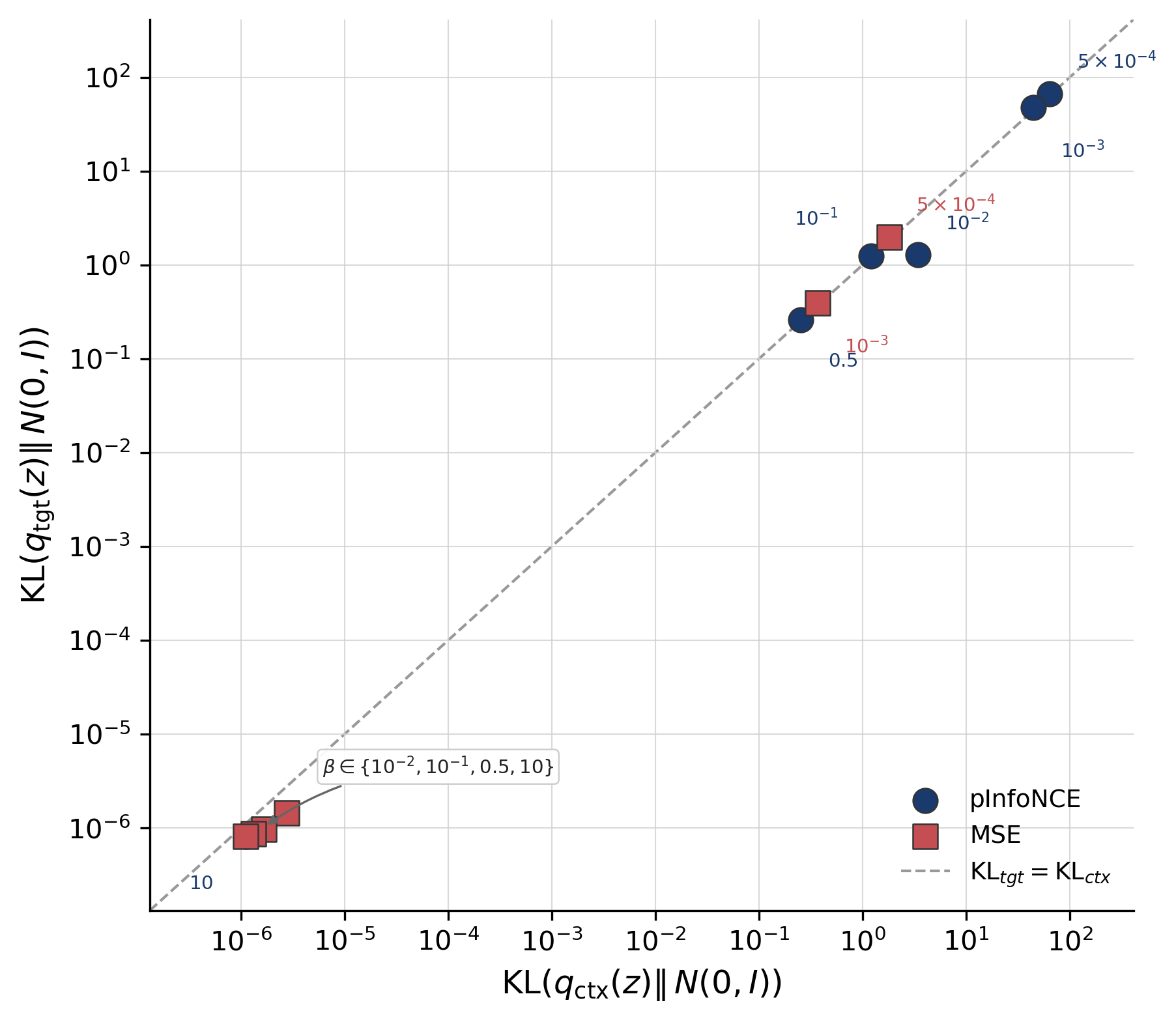}}
        \caption{\footnotesize{Context and target representations collapse together.}}
        \label{fig:mot2}
    \end{subfigure}
    \caption{\footnotesize{Failure of representation-level IB on JEPA (Eq.~(\ref{eq:naive_ib_jepa}), compression term approximated by the compression-rate upper bound; predictive term implemented using InfoNCE or MSE). (a) Increasing $\beta$ degrades performance under both losses, with MSE collapsing substantially even at the smallest $\beta$. (b) For both losses, compressing $z_1$ reduces target information $z_2$ by a comparable amount through the EMA update.}}
    \label{fig:intro}
\end{figure}

We consider the standard multi-view self-supervised setting, where two views $v_1=T_1(x)$ and $v_2=T_2(x)$ are generated from a sample $x$ via transformations $T_1(\cdot)$ and $T_2(\cdot)$, and are approximately redundant with respect to an unknown task variable $y$ under the multi-view assumption, i.e., $I(v_1;y|v_2)\approx 0$ and $I(v_2;y|v_1)\approx 0$~\cite{multi-view-assumption}. Consequently, the cross-view information $I(v_1;v_2)$ serves as a surrogate for task-relevant information, making its preservation central to multi-view representation learning~\cite{spectral_graph_theory}.

However, since the data distribution is fixed, $I(v_1;v_2)$ cannot be optimized directly. Instead, JEPA learns a context representation $z_1$ and a target representation $z_2$ through a context encoder $p_{\theta}(z_1|v_1)$ and a target encoder $p_{\bar{\theta}}(z_2|v_2)$, with $\bar{\theta}$ updated as an Exponential Moving Average (EMA) of $\theta$ to avoid collapse~\cite{BYOL}, and trains a predictor $q_{\phi}(z_2|z_1)$ so that $z_1$ predicts $z_2$. By the Data Processing Inequality (DPI), $I(z_1;z_2)\leq I(v_1;v_2)$, making this cross-view predictive objective a natural surrogate for maximizing $I(v_1;v_2)$ -- which is why many contrastive and predictive methods similarly encourage representations to preserve cross-view information by increasing the dependence between $z_1$ and $z_2$~\cite{InfoMax,InfoNCE,InfoCL,InfoMin}.

\begin{figure*}[t]
    \centering
    \begin{subfigure}[t]{0.38\textwidth}
        \centering
        \raisebox{0.43cm}{%
        \hspace{0.5cm}\includegraphics[width=\linewidth]{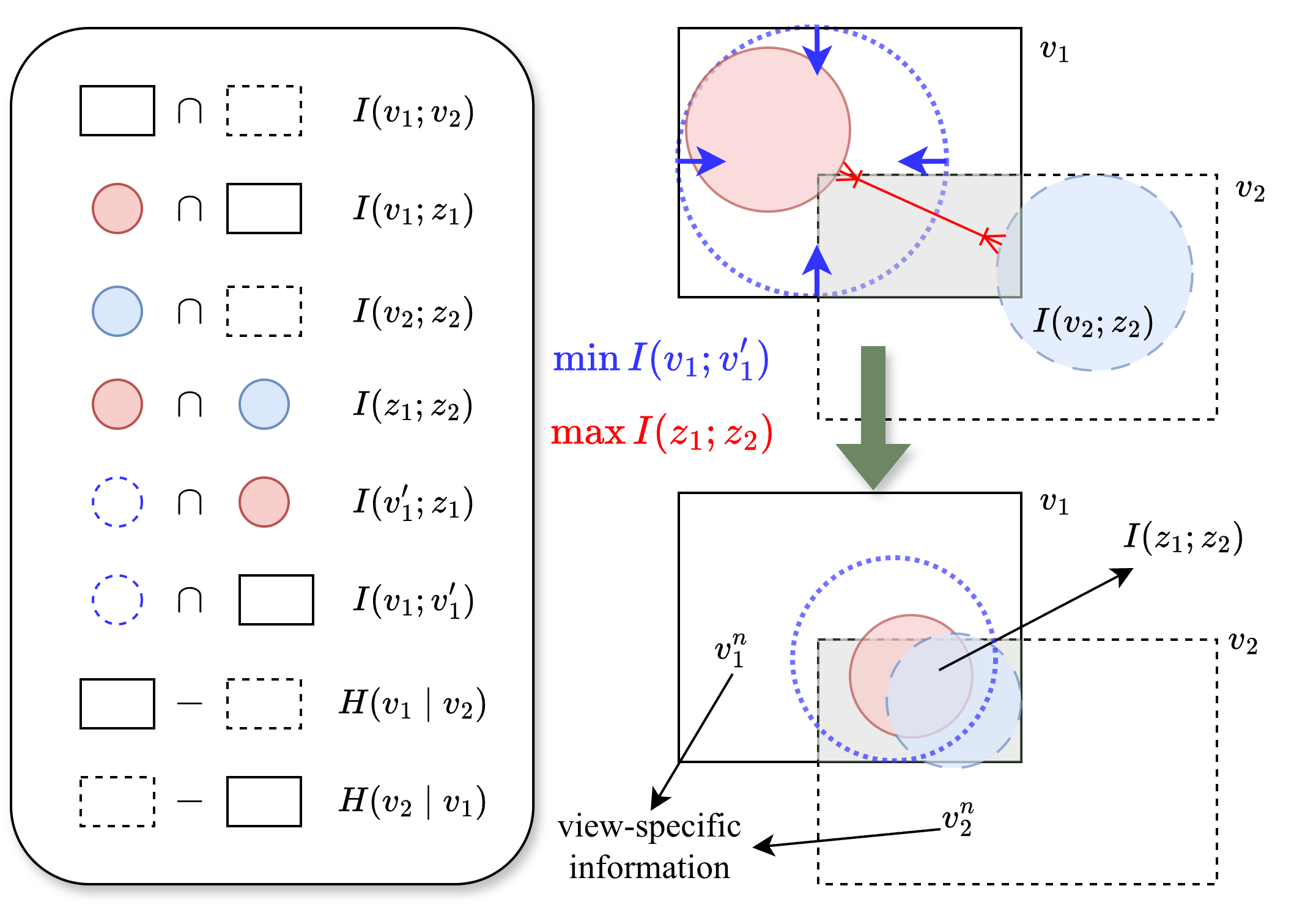}}
        \caption{\footnotesize{Information-theoretic interpretation of CIB-JEPA.}}
        
        \label{fig:info}
    \end{subfigure}
    \hspace{0.001\textwidth}
    \begin{subfigure}[t]{0.56\textwidth}
        \centering
        \includegraphics[width=\linewidth]{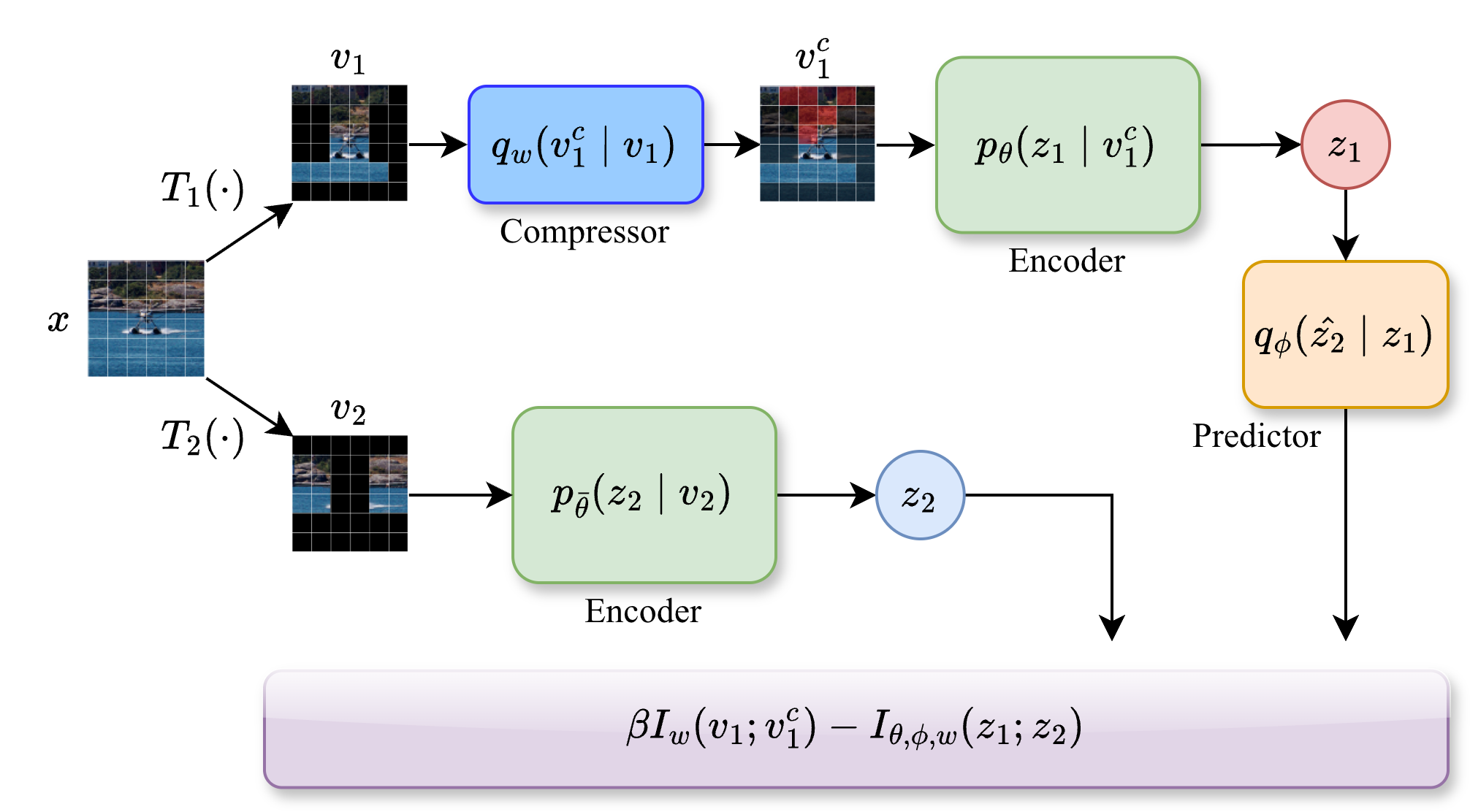}
        \caption{\footnotesize{CIB-JEPA framework.}}
        \label{fig:model}
    \end{subfigure}
    \caption{\footnotesize{Overview of CIB-JEPA. (a) Information-theoretic interpretation: the compression term suppresses view-specific information while the predictive term preserves cross-view information. (b) CIB-JEPA framework, where a trainable compressor produces a compressed context observation before JEPA prediction.}}
    \label{fig:general_framework}
    \vspace{-.2in}
\end{figure*}

While maximizing $I_{\theta,\phi}(z_1;z_2)$ encourages representations to preserve cross-view information, it does not explicitly constrain the view-specific information retained in the representation; a desirable objective should instead suppress this unnecessary information as well. Fig.~\ref{fig:info} illustrates this by decomposing the context representation's information into predictive cross-view and view-specific components.

A principled approach to controlling view-specific information while preserving cross-view information is through the IB principle~\cite{IB}.
In supervised learning, reconstruction-based models, and predictive representation learning, IB seeks representations that preserve information relevant to a target variable while discarding irrelevant information about the input with respect to the target~\cite{VIB, beta-VAE, pVIB}.
Extending this principle to JEPA suggests learning a context representation $z_1$ that retains the information required to predict $z_2$ while discarding unnecessary information from $v_1$.
This leads to the objective 
\begin{equation} \footnotesize
\min_{p_{\theta}(z_1|v_1), q_{\phi}(\hat z_2|z_1)} \beta I_{\theta}(z_1;v_1)-I_{\theta, \phi}(z_1;z_2), 
\label{eq:naive_ib_jepa}
\end{equation}
where the first term encourages compression of the context view $v_1$, while the second term encourages preservation of cross-view information between the learned representations of the context and target views.
However, the two terms in~(\ref{eq:naive_ib_jepa}) do not naturally compete with each other as they do in conventional IB formulations. In JEPA, the supervisory signal $z_2$ follows the context representation $z_1$ through the EMA update. Consequently, stronger compression not only reduces $I_{\theta}(z_1;v_1)$, but also weakens the supervisory representation $z_2$. 
Fig.~\ref{fig:intro} shows that both representations become progressively less informative as the bottleneck strength increases, regardless of whether the predictive term is implemented with InfoNCE or the MSE loss used elsewhere in this work, indicating that this failure mode is a consequence of compressing the representation that supervises the EMA target, rather than an artifact of the predictive objective.
As a result, the optimization can reduce both terms in Eq.~(\ref{eq:naive_ib_jepa}) simultaneously by jointly reducing the information content of the two representations, rather than by isolating predictive information. 
This suggests that effective IB learning in JEPA should avoid directly constraining the context representation. 
This view is consistent with recent works using VICReg~\cite{VICReg} and SIGReg~\cite{C-JEPA,SIGReg} regularizers to make $z_1$ more expressive, showing that isotropic, informative representations can improve performance.

In this regard, we revisit the compression term in (\ref{eq:naive_ib_jepa}).
While the objective seeks to reduce the information that the context representation $z_1$ retains about the context view $v_1$, this does not require compression to be imposed directly on the representation itself. 
Instead, we introduce a trainable compressor $p_w(v_1^c|v_1)$ that produces a compressed context observation $v_1^c$, yielding the Markov chain $v_1 \rightarrow v_1^c \rightarrow z_1$. 
Fig.~\ref{fig:model} shows the CIB-JEPA architecture.
By the DPI, $I(v_1;z_1)\leq I(v_1;v_1^c)$, so reducing $I(v_1;v_1^c)$ indirectly limits the information that can be encoded into the context representation $z_1$.
We therefore view $I(v_1;v_1^c)$ as an alternative surrogate compression objective that avoids directly constraining the learned representation.
Unlike representation-level compression, the bottleneck is applied only to the context pathway and is not directly applied to the target input or target-encoder pathway. Consequently, the predictive signal remains informative throughout training, preventing the optimization from trivially satisfying the bottleneck objective by jointly compressing both $z_1$ and $z_2$. Section~\ref{sec:why_context_compression} provides an information-theoretic interpretation for why this objective preferentially suppresses view-specific information while preserving predictive information.
The resulting context-bottleneck objective is
\begin{equation} \footnotesize
\min_{p_{\theta}(z_1|v_1^c),\,q_{\phi}(\hat z_2|z_1),\,p_w(v_1^c|v_1)}
\beta I_w(v_1;v_1^c) - I_{\theta,\phi}(z_1;z_2),
\label{eq:cib_jepa}
\end{equation}
which realizes the IB principle by compressing the context observation rather than the learned representation. We refer to~(\ref{eq:cib_jepa}) as the CIB-JEPA objective, implementable through mechanisms that reduce $I_w(v_1;v_1^c)$, subject to two requirements: (i) $v_1^c$ must remain compatible with the patch-based input format expected by the JEPA encoder rather than being an independently learned embedding, and (ii) the compression mechanism should provide a tractable proxy for controlling compression. Reconstruction-based approaches that encode $v_1$ into a latent code and decode it back~\cite{VIB,pVIB} may require an additional decoder and introduce modeling complexity, while corruption-based approaches, such as injecting noise directly into $v_1$, preserve the input format but do not directly provide a simple, tractable measure of the resulting reduction in $I_w(v_1;v_1^c)$. Patch selection satisfies both requirements: the selected context patches can be passed directly to the JEPA encoder without a decoder, and the number of retained patches gives a simple sparsity measure for controlling context compression. We therefore implement the bottleneck using a trainable patch-selection compressor. Input-level bottlenecks have been used for salient-region discovery and interpretability, typically guided by a supervised label~\cite{Zhmoginov2020,IBA,L2X}, while learned or informed masking has been explored via adversarial~\cite{ADIOS}, attention-guided~\cite{AttMask,SelfGuidedMAE}, and salience-based~\cite{AdaMAE,SBAM} selection in self-supervised learning; a concurrent analysis further links JEPA masking to a moving-target shortcut distinct from our rate-penalized mechanism~\cite{Xie2026}.

Following the view construction of I-JEPA~\cite{JEPA}, target blocks are first sampled to form the target view $v_2$, a larger context region is specified, and context patches are defined as those in the context region but not in the target blocks, forming $v_1$. The compressor scores each context patch, converts the scores into patch-retention probabilities via a sigmoid, and thresholds them into a binary selection mask $m$ defining $v_1^c$; since this hard selection is not differentiable, we use a straight-through estimator (STE)~\cite{STE}, with the hard mask in the forward pass and the soft probabilities in the backward pass. The compressed observation $v_1^c$ replaces $v_1$ throughout the JEPA pipeline.
The predictive term $I_{\theta,\phi}(z_1;z_2)$ is approximated by the standard JEPA prediction loss (MSE between $\hat z_2$ and $z_2$), while the compression term $I_w(v_1;v_1^c)$ is approximated by the sparsity of $m$, which encourages $v_1^c$ to retain fewer patches. This yields
\begin{equation} \footnotesize\label{eq:cib_jepa_loss}
\mathcal{L}_{\text{CIB}} = \mathbb{E}_{(v_1,v_2)} \left[ \|\hat z_2-z_2\|_2^2 + \beta \|m\|_1 \right],
\end{equation}
where $\beta$ controls the bottleneck strength. Although mask sparsity is not equivalent to minimizing $I_w(v_1;v_1^c)$, Eq.~(\ref{eq:cib_jepa_loss}) provides a simple and tractable implementation of Eq.~(\ref{eq:cib_jepa}).

\begin{table}[t]
\centering
\caption{\footnotesize{Linear probing accuracy (\%, mean $\pm$ std, 3 seeds).}}
\label{tab:linear_probe}
\footnotesize
\setlength{\tabcolsep}{3pt}
\resizebox{\columnwidth}{!}{%
\begin{tabular}{lcccccccc}
\toprule
&
\multicolumn{4}{c}{Pretrain: STL-10} &
\multicolumn{4}{c}{Pretrain: Tiny-ImageNet} \\
\cmidrule(lr){2-5}
\cmidrule(lr){6-9}
Method
& STL10 & CIFAR10 & DTD & EuroSAT
& TinyIN & CIFAR10 & DTD & EuroSAT \\
\midrule
JEPA~\cite{JEPA}
& 56.29$\pm$0.42 & 56.28$\pm$0.37 & 17.93$\pm$0.26 & 78.48$\pm$0.35
& 16.00$\pm$0.18 & 55.28$\pm$0.41 & 18.72$\pm$0.22 & 77.39$\pm$0.31 \\
C-JEPA~\cite{C-JEPA}
& 49.94$\pm$0.51 & 53.51$\pm$0.46 & 17.66$\pm$0.24 & 79.06$\pm$0.28
& 12.73$\pm$0.21 & 51.11$\pm$0.46 & 16.12$\pm$0.25 & 78.59$\pm$0.33 \\
VJEPA~\cite{VJEPA}
& 57.67$\pm$0.39 & 55.92$\pm$1.34 & 19.41$\pm$0.31 & 78.69$\pm$0.27
& \textbf{16.50$\pm$0.20} & 54.68$\pm$0.38 & 19.79$\pm$0.29 & \textbf{79.96$\pm$0.25} \\
VIB-JEPA~\cite{VIB-JEPA}
& 56.34$\pm$0.44 & 55.87$\pm$0.40 & 17.87$\pm$0.23 & 78.06$\pm$0.80
& 16.31$\pm$0.19 & 54.18$\pm$0.35 & 18.40$\pm$0.27 & 79.09$\pm$0.28 \\
MVIB~\cite{MVIB}
& 40.86$\pm$0.63 & 43.09$\pm$0.28 & 11.65$\pm$0.34 & 61.61$\pm$0.52
& 6.66$\pm$0.29 & 42.31$\pm$0.55 & 10.59$\pm$0.37 & 60.59$\pm$0.47 \\
IB in JEPA (naive)
& 53.90$\pm$0.48 & 52.30$\pm$0.45 & 16.70$\pm$0.28 & 76.17$\pm$0.39
& 14.66$\pm$0.23 & 50.56$\pm$0.49 & 16.01$\pm$0.24 & 75.98$\pm$0.42 \\
CIB-JEPA (random) & 54.79$\pm$0.91 & 54.94$\pm$1.01 & 16.70$\pm$0.39
& 76.89$\pm$1.02 & 14.91$\pm$0.34 & 52.11$\pm$0.87 & 16.83$\pm$0.42 & 76.92$\pm$0.78 \\
\rowcolor{gray!15}
CIB-JEPA (Ours)
& \textbf{59.72$\pm$0.31} & \textbf{58.68$\pm$0.27} & \textbf{19.84$\pm$0.22} & \textbf{80.28$\pm$0.24}
& 16.48$\pm$0.17 & \textbf{57.22$\pm$0.29} & \textbf{20.80$\pm$0.21} & 78.48$\pm$0.26 \\
\bottomrule
\end{tabular}}
\end{table}

\begin{figure}[t]
\centering
\includegraphics[scale =0.25]{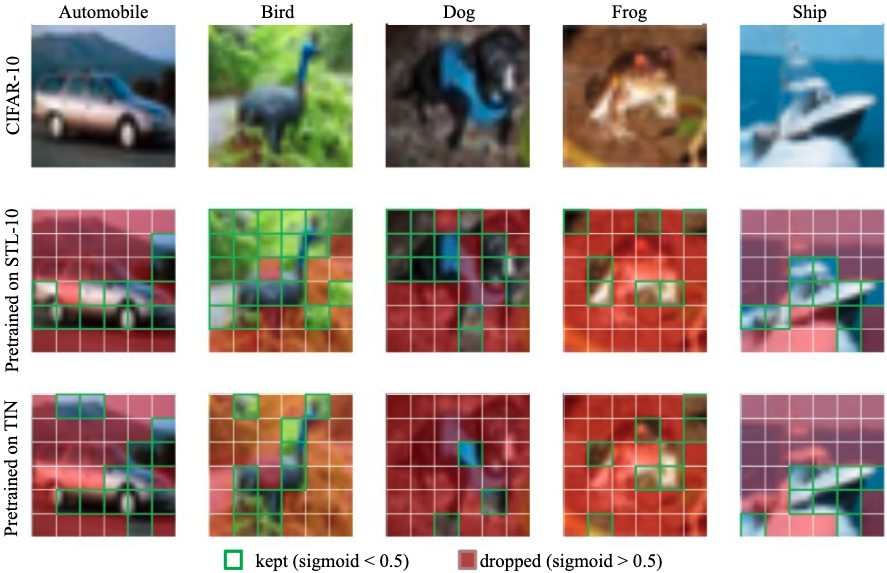}
\vspace{-.1in}
\caption{\footnotesize{Examples of learned observation masks on CIFAR-10 images, using context encoders pretrained on STL-10 (middle row) and Tiny-ImageNet (bottom row). Green patches are retained and red patches are suppressed. The learned masks frequently retain salient object regions while suppressing large portions of the background.}}
\label{fig:masks}
\end{figure}

\vspace{-.1in}
\subsection{\small Information-Theoretic Interpretation of Context Compression}
\label{sec:why_context_compression}
This part provides an information-theoretic interpretation of how the context bottleneck in Eq.~(\ref{eq:cib_jepa}) encourages the retention of cross-view predictive information while suppressing view-specific information. Consider the decomposition $v_1=(v_{1,s},v_{1,n})$, where $v_{1,s}$ and $v_{1,n}$ represent shared and view-specific information, respectively. To simplify the analysis, we consider the idealized assumption that the target representation depends only on the shared component, i.e., $z_2 \perp v_{1,n}\mid v_{1,s}$. Under this simplifying assumption, the mutual information admits the following interpretation.
\begin{equation} \footnotesize
\begin{aligned} 
I(v_1;z_2) &= I(v_{1,s},v_{1,n};z_2) = I(v_{1,s};z_2) + I(v_{1,n};z_2|v_{1,s}) = I(v_{1,s};z_2).
\end{aligned}
\end{equation}
Under this assumption, only information about $v_{1,s}$ can contribute to predicting $z_2$. The compression term can similarly be decomposed as
\begin{equation} \footnotesize
I(v_1;v_1^c) = I(v_{1,s},v_{1,n};v_1^c) = I(v_{1,s};v_1^c) + I(v_{1,n};v_1^c|v_{1,s}).
\end{equation}
The first term measures the shared information retained in the compressed observation, whereas the second captures the retained view-specific information. Since the compression term in Eq.~(2) penalizes both components, retaining information about $v_{1,n}$ increases the compression cost without improving the predictive information $I(z_1;z_2)$. Moreover, CIB-JEPA follows the Markov chain $v_1 \rightarrow v_1^c \rightarrow z_1$. By the DPI, information removed from the compressed observation cannot reappear in the learned representation. Therefore, the joint optimization of $\min I(v_1;v_1^c)$ and $\max I(z_1;z_2)$ creates a selective pressure to preserve information shared across views while suppressing view-specific information. This interpretation is consistent with the improved robustness to view-specific perturbations observed in Section~\ref{sec:results}.

\vspace{-.15in}
\section{Results}
\vspace{-.05in}
\label{sec:results}
\begin{figure}[t]
\centering
\includegraphics[width=0.70\columnwidth]{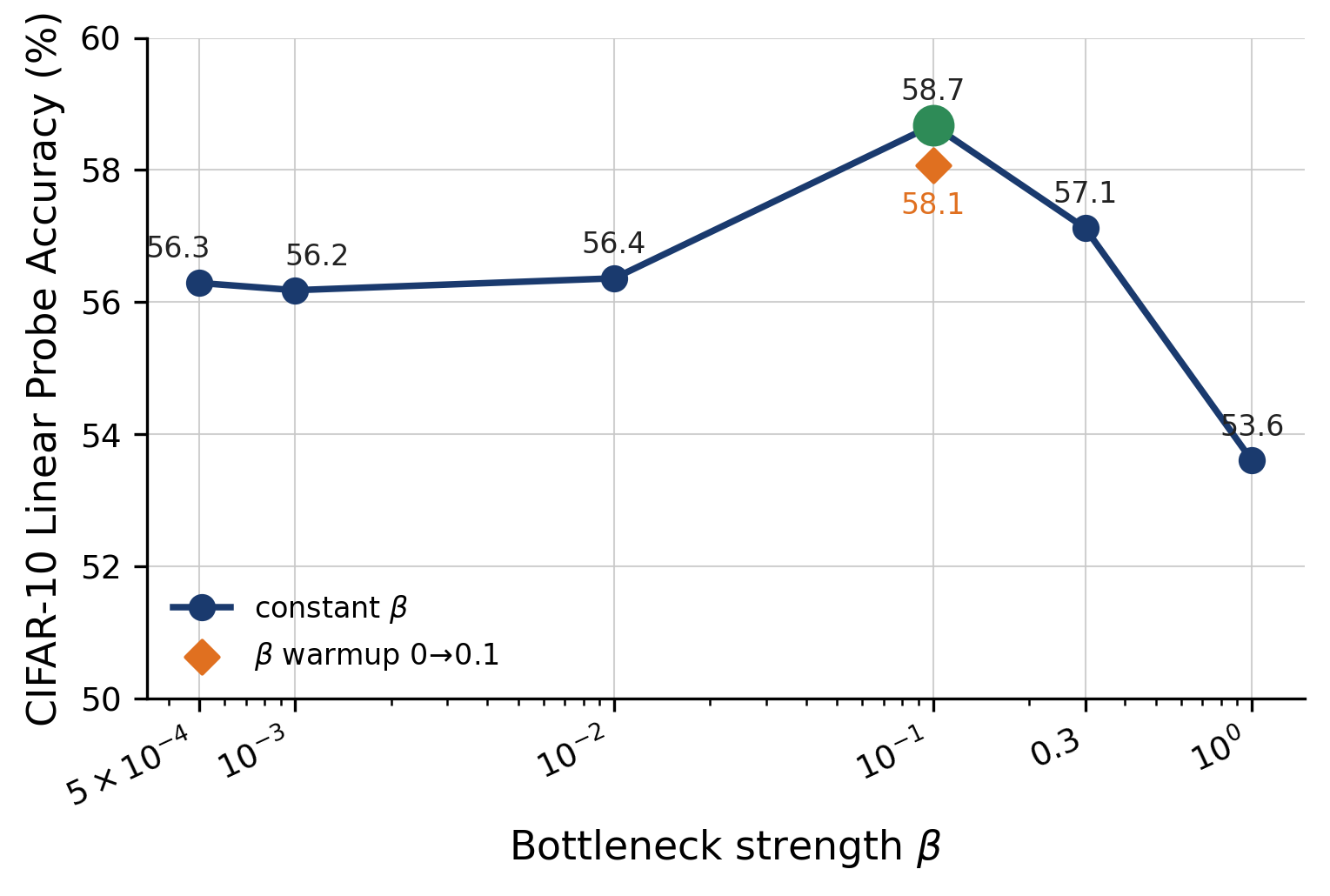}
\vspace{-.1in}
\caption{\footnotesize{Linear probing accuracy as a function of the context-level bottleneck strength $\beta$ in CIB-JEPA.}}
\label{fig:beta_ablation}
\end{figure}
We evaluate CIB-JEPA on STL-10 and Tiny-ImageNet using a ViT-based architecture with a six-layer context encoder and a six-layer predictor operating on 128-dimensional latent tokens ($6\times6$ patches on $96\times96$ images), training all methods under the same protocol (optimizer, learning-rate schedule, batch size, training duration, and EMA target updates) for a fair comparison, and reporting results averaged over three random seeds via linear probing on CIFAR-10, DTD, and EuroSAT. For CIB-JEPA, $\beta=0.1$ throughout on STL-10, and linearly increased from $0$ to $0.1$ over the first 100 epochs on Tiny-ImageNet. The context bottleneck is a trainable patch selector producing binary masks, optimized jointly with the representation learning objective. We investigate (i) representation quality and transfer performance relative to JEPA and other baselines, (ii) the effect of $\beta$ on the compression-performance trade-off, and (iii) the robustness of the learned representations to view-specific perturbations and the behavior of the learned context masks.


\noindent
\textit{\textbf{Linear Evaluation:}}
We first evaluate representation quality using linear probing. Table~\ref{tab:linear_probe} shows that CIB-JEPA improves over JEPA in all eight settings: the highest accuracy on all datasets when pretrained on STL-10, and the best transfer performance on CIFAR-10 and DTD when pretrained on Tiny-ImageNet, while remaining competitive on Tiny-ImageNet and EuroSAT, whereas the representation-level bottleneck variants IB in JEPA (naive) and VIB-JEPA generally fail to consistently improve upon JEPA. To verify that this improvement comes from \emph{learned} selection rather than simply from a reduced context size, we evaluate a control in which context patches are dropped uniformly at random at a fixed rate of $30\%$, closely matching CIB-JEPA's average token budget at $\beta=0.1$; as shown in Table~\ref{tab:linear_probe}, this control falls below both CIB-JEPA \emph{and} JEPA, indicating that indiscriminate context reduction is actively harmful and that CIB-JEPA's gain depends specifically on its learned, rate-penalized patch selection.

\begin{figure}[t]
\centering
\includegraphics[width=\columnwidth]{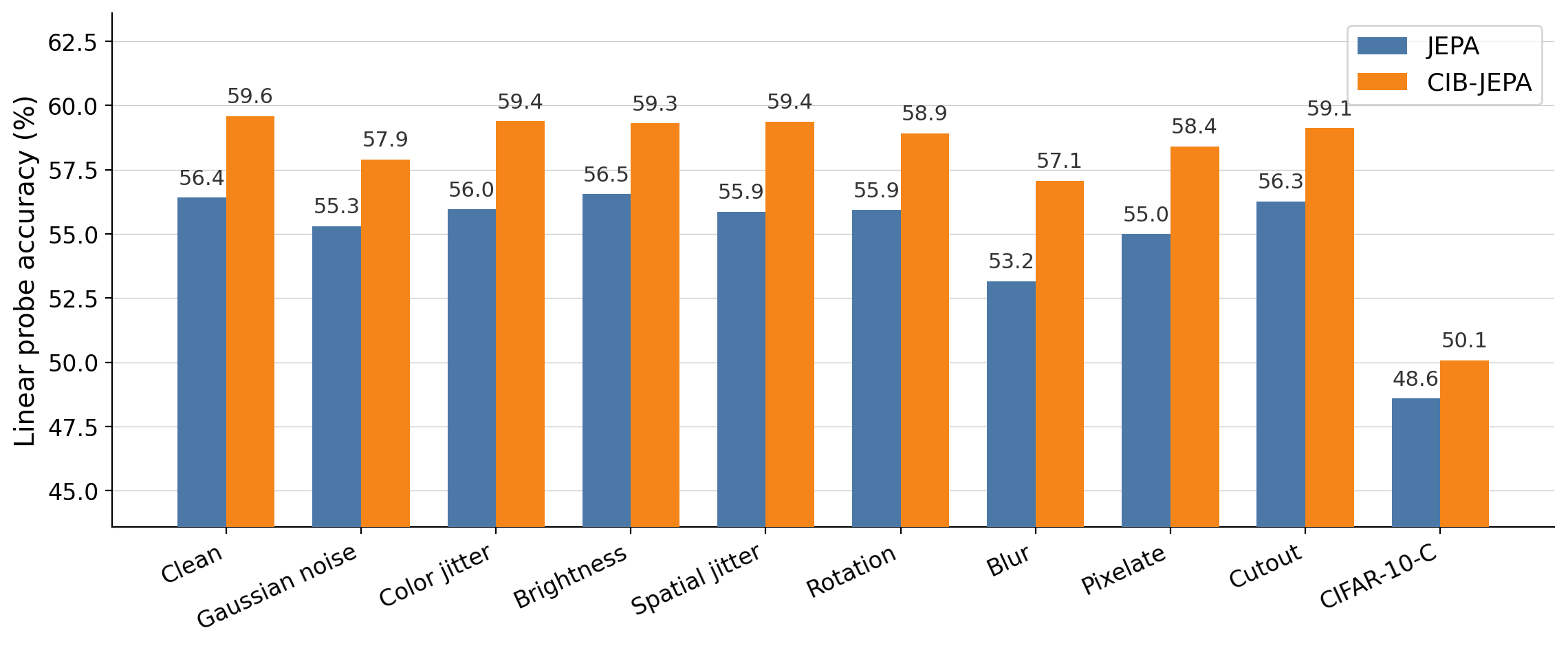}
\vspace{-.3in}
\caption{\footnotesize{Linear probing accuracy under eight view-specific perturbations and a sample of CIFAR10-C corruptions, evaluated on the STL-10-pretrained model. CIB-JEPA consistently achieves higher accuracy than JEPA across all evaluated perturbation types.}}
\label{fig:robustness}
\end{figure}

\noindent
\textit{\textbf{Effect of the Bottleneck Strength:}}
Fig.~\ref{fig:beta_ablation} shows that moderate compression improves performance over JEPA ($56.28\%$), reaching a maximum of $58.68\%$ at $\beta=0.1$. Beyond this point, performance gradually declines and drops to $53.62\%$ at $\beta=1.0$, indicating that excessive compression removes information required for accurate prediction. This behavior is consistent with the information bottleneck principle, where moderate compression improves representation quality while overly aggressive compression degrades it. Notably, when $\beta$ is close to zero, CIB-JEPA performs nearly identically to JEPA ($56.3\%$ vs.~$56.28\%$), suggesting that the observed gains arise from the bottleneck regularization rather than the presence of the compressor alone.

\noindent
\textit{\textbf{Robustness to View-Specific Perturbations:}}
The analysis in Section~\ref{sec:why_context_compression} predicts that CIB-JEPA should suppress view-specific information while preserving predictive information. To evaluate this behavior, we compare linear probing accuracy under different view-specific perturbations, as well as a broader, standard corruption benchmark (CIFAR10-C). As shown in Fig.~\ref{fig:robustness}, CIB-JEPA retains a higher absolute accuracy than JEPA across all evaluated perturbation types, including CIFAR10-C, consistent with the motivation behind CIB-JEPA.

\noindent
\textit{\textbf{Analysis of Learned Observations:}}
To better understand what information is retained by the learned context bottleneck, Fig.~\ref{fig:masks} visualizes the observation masks produced after pretraining. Across both STL-10 and Tiny-ImageNet, the compressor frequently retains patches that overlap with salient object structures while suppressing large portions of the background, despite being trained solely through the self-supervised objective in Eq.~(\ref{eq:cib_jepa}). This suggests that the bottleneck concentrates its limited capacity on salient image regions relevant for cross-view prediction, while suppressing less relevant ones.

\vspace{-.2in}
\section{Conclusion}
This work introduced CIB-JEPA, a context-level information bottleneck framework that applies compression to the context observation rather than the learned representation in JEPA. Linear evaluation showed that CIB-JEPA consistently outperforms JEPA, with gains that vary across datasets and compared methods, while the bottleneck ablation revealed a compression-performance trade-off: moderate compression improves downstream performance, whereas excessive compression discards information required for prediction. Robustness experiments and learned context-mask visualizations further showed that CIB-JEPA retains its accuracy advantage under image perturbations while yielding sparse, predictive context selection.

\clearpage
\balance
\bibliographystyle{IEEEtran}
\bibliography{main}

\end{document}